\documentclass[10pt]{article}
\usepackage[preprint]{tmlr}
\usepackage{amsmath,amssymb,amsthm,booktabs,graphicx}
\usepackage{microtype}
\microtypesetup{expansion=false}
\usepackage{hyperref}
\usepackage{url}
\hypersetup{pdfauthor={},pdftitle={Lossy Calibration Archives for Exact Model Repair},colorlinks=true,citecolor=blue,urlcolor=blue,linkcolor=blue}
\newtheorem{theorem}{Theorem}
\newtheorem{lemma}{Lemma}
\newcommand{\Qfix}{Q_{\mathrm{fix}}}
\title{Lossy Calibration Archives for Exact Model Repair}

\author{
    \name Priyank Jayraj \email priyank.jayraj@pilani.bits-pilani.ac.in \\
    \name Taresh Bansal \email h20201945@pilani.bits-pilani.ac.in \\
    \name Shubham Sharma \email p20240036@pilani.bits-pilani.ac.in \\
    \name Devanshu Sahoo \email p20250049@pilani.bits-pilani.ac.in \\
    \name Uday Mittal \email p20240046@pilani.bits-pilani.ac.in \\
    \addr Birla Institute of Technology and Science, Pilani, Pilani, Rajasthan, India
}

\begin{document}
\maketitle
\begin{abstract}
Low-bit language models use calibration text to choose each weight from a small
set of allowed values. When a calibration record is removed, those choices may
need to change. Rebuilding from text costs computation, while caching exact
internal features costs storage. We show that a lossy feature archive can still
recover the exact weight choices. It stores bounds rather than exact values and
accepts a choice only when every value within those bounds gives the same answer.
If a choice is unresolved, the service can recompute features from retained records.
For a fixed feature extractor, we prove that every repair that passes verification
and commits matches fresh reconstruction in both weight codes and reusable state.
Complete DistilGPT2 and GPT2 repairs recover 42.47 and 84.93 million weight values.
Three of four settings passed all prediction-quality checks. Compressed states use
7.01--7.86\% less storage than optimized lossless caches. On one DistilGPT2
target that passed the quality checks, six paired timing blocks show 33.7\% less
repair time than reconstruction from stored tokens. The compressed archive lies
between the smaller token archive and the faster lossless cache.
\end{abstract}

\section{Introduction}
A low-bit language model stores each weight using a small number of allowed
values. Choosing these values well requires more than rounding every weight
independently. Calibration text reveals which weight errors affect the model's
internal computations, allowing later choices to compensate for earlier ones.
This makes calibration a useful input to deployment and a dependency that must
be maintained.\footnote{Generative AI assisted manuscript writing and images.}

Consider a service that keeps several quantized versions of a checkpoint. A
calibration record is later found to be duplicated, corrupted, or outside the
approved collection. The service must rebuild the weights defined by the
retained records. It must also preserve enough information to handle the next
removal. The deployed model alone does not contain the evidence used to choose
its weights. An archive therefore forms part of the maintained system.

The straightforward options spend different resources. Retaining tokenized
text gives a compact archive, but repair must run the feature extractor again.
Caching exact features avoids that work, but requires more storage. Retaining
aggregate calibration matrices can reduce arithmetic, yet the aggregate may no
longer identify the contribution of one record. Each choice changes the cost
of maintaining a model over successive requests.

We ask whether the archive can discard feature information while preserving
exact repair. The apparent obstacle is that adaptive quantization uses those
features throughout a sequence of weight decisions. An error in one decision
can change the calculations for many later weights. A compressed value that
merely approximates the original feature is therefore not enough.

Our answer is to preserve a set of possible feature values and certify the
weight decisions for the whole set. A weight code is one of the allowed output
values. Every code owns a region of adjusted values that round to it. If all
feature values admitted by the archive lead into that region, the code is known
exactly even though the original feature bits are not. The verifier repeats this
argument along the adaptive sequence. It requests retained-source replay only
when the archive cannot resolve a decision.

\paragraph{The contribution.}
The central result is that lossy evidence can support both exact adaptive codes
and a reusable successor state. The state matters because a one-time repair is
not the whole maintenance problem. After deleting a record, the next request
must start from evidence that still describes the retained collection. We give
a canonical state construction, meaning one fixed byte representation for each
retained collection, and prove equality with fresh reconstruction at every step.

\begin{figure}[t]
\centering
\includegraphics[width=\textwidth]{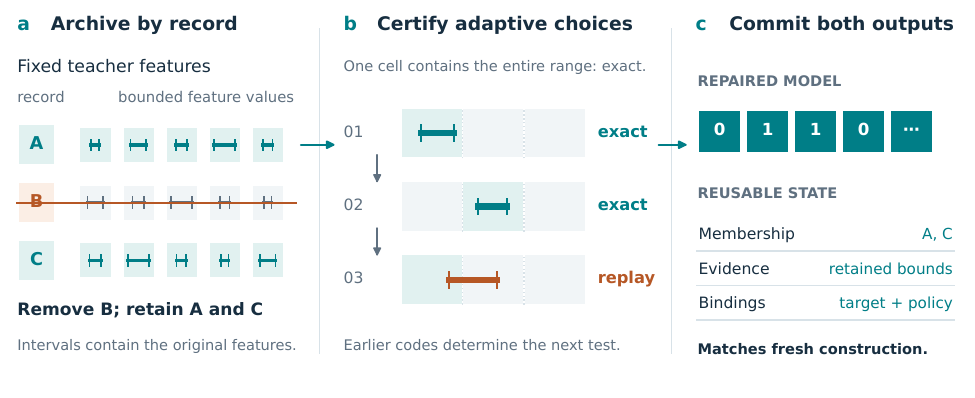}
\caption{Exact repair from a lossy calibration archive. Preparation evaluates
records with a fixed feature extractor and checks their compressed bounds.
Repair discards the removed record's descriptor and certifies the new weight
choices. Ambiguity may require replay of retained records. A successful commit
publishes the repaired model and the state needed for the next removal.}
\label{fig:overview}
\end{figure}

The method fixes the original checkpoint as the feature extractor, called the
\emph{teacher}. Each record then has the same features regardless of which other
records remain. This gives an exact reference for deletion and makes surviving
source archives reusable. Repair here updates calibration membership for this fixed checkpoint. Its predictive quality is evaluated against a
matched sequential procedure that allows earlier quantized layers to change
later features.

\paragraph{Practical value.}
A complete service study must charge the archive and the computation together.
We compare compressed evidence, optimized lossless features, and a minimal
archive of retained tokens, model codes and target metadata. The resulting
storage--latency curve exposes a useful middle choice. Compression reduces
live bytes relative to the lossless cache while avoiding the full feature
reconstruction required by the smaller token archive. Correctness checks cover every weight and the complete successor state.

Adaptive weight rounding is established by QuIP~\citep{quip}. Our contribution
is the evidence and successor state that support its exact repair after removal.
Section~\ref{sec:intuition}
shows how uncertain features yield an exact changed code. Sections~\ref{sec:target}
and~\ref{sec:certificate} define the target and its executable certificate.
Section~\ref{sec:correctness} gives the repeated-repair guarantee. The experiments measure model equality, source work,
storage, latency and predictive quality. Full proofs and runtime details follow
the references.

\section{What must the archive remember?}
\label{sec:intuition}
Four-bit weights use sixteen allowed values, called \emph{codes}. Calibration
adjusts one weight at a time. Feature-derived coefficients carry earlier rounding
errors into later choices. Deletion changes these coefficients, so exact repair
must recover the entire adaptive sequence of codes.

\begin{figure}[t]
\centering
\includegraphics[width=\textwidth]{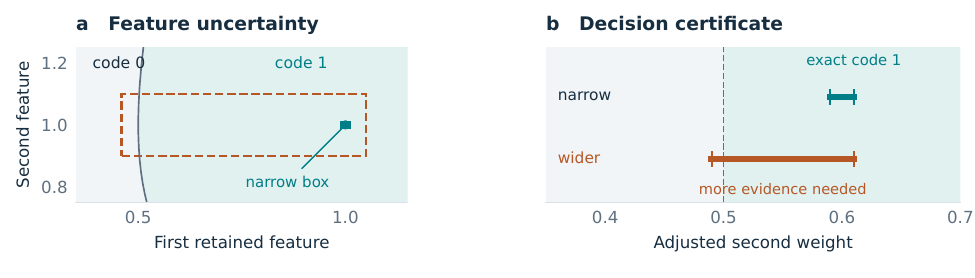}
\caption{Uncertainty can preserve an exact decision. (a) The toy example's
feature box lies wholly in the region for code one. The wider dashed box is
illustrative. (b) Enclosing adjusted-weight intervals give an exact choice or
request more evidence. A value exactly on the rounding boundary rounds down.}
\label{fig:decision}
\end{figure}

\paragraph{A changed code from uncertain features.}
Let two weights be $(0.4,0.4)$ with allowed values $\{-1,0,1\}$.
Two records have features $(1,1)$ and $(-1,1)$. Their cross-products cancel,
so both weights round to zero. Delete the second record, and write the retained features as $(x_1,x_2)$.
With ridge one, the coefficient carrying the first rounding error to the second weight becomes
$c=x_1x_2/(1+x_2^2)=1/2$. The adjusted weight is then
$v_2=0.4+c(0.4-0)=0.6$, changing its code to one.

The retained archive stores $x_1,x_2\in[0.99,1.01]$ instead of the original bits.
Interval arithmetic gives $c\in[0.9801/2.0201,1.0201/1.9801]$ and
$v_2\in[0.59,0.61]$. Every possible value rounds to one
(Figure~\ref{fig:decision}). Thus the revised output $(0,1)$ is exact without
recovering either feature's original bits.

\paragraph{Three separate objects.}
The model contains deployed codes; repair state retains membership and evidence
for the next deletion; execution history records work, replay and failure.
Identical codes need not imply identical states or costs.

\section{The reconstruction target}
\label{sec:target}
The reconstruction specification fixes a pretrained checkpoint $W$, identified
token records $\mathcal D_0$, teacher $T(W)$, tokenizer, record boundaries,
stage/coordinate order, rounding grids, positive ridge parameters and positive
original normalization $N_0$. Deletion changes only membership. Experiments use
the original checkpoint as teacher, $T(W)=W$.

\subsection{Source-local features}
A stage is one calibrated affine transformation. Its input features describe
what each weight acts on. For each token, the feature extractor produces a
vector with one entry per input coordinate. Placing these vectors side by side
gives a matrix. The row dot products record which coordinates tend to vary
together in the calibration records. They determine how an error in one weight
can be compensated by later choices.

A record is an identified token sequence processed as a separate input. Its
positions and evaluation boundaries stay fixed after deletion. This is what
makes its features source-local: removing another record changes which matrices
are concatenated, but not the surviving matrices themselves. The archive can
therefore keep surviving descriptors unchanged while the quantizer recomputes
the decisions they jointly imply.

For stage $\ell$ and record $j$, let $d_\ell$ be the feature width and $t_j$ the
token count. Let $F_\ell$ denote the declared finite CPU evaluator, and let
$\mathbb Q$ denote the rational numbers. Define the feature matrix
\[
 X_{\ell j}=F_\ell(T(W),j)\in\mathbb Q^{d_\ell\times t_j}.
\]
Each binary64 output is treated exactly as a dyadic rational, an integer times
a power of two. Appendix~\ref{app:runtime} specifies the evaluator.

The evaluator processes each record independently. For retained membership
$R\subseteq\mathcal D_0$, concatenate its features in canonical source order to
form $X_\ell(R)$. Let $\lambda_\ell>0$ be the stage's ridge parameter, $I$ the
identity matrix, and $\top$ denote transpose. Define its regularized
second-moment matrix
\begin{equation}
 H_\ell(R)=\lambda_\ell I+
 \frac{X_\ell(R)X_\ell(R)^\top}{N_0},\qquad\lambda_\ell>0.
 \label{eq:metric}
\end{equation}
The positive ridge makes the matrix positive definite. Fixing $N_0$ keeps the unnormalized ridge $\beta=\lambda_\ell N_0$
constant across deletions. If $T$ tokens remain, multiplying $H$ by $N_0/T$
gives their average Gram plus ridge $\lambda_\ell N_0/T$. Thus the declared
policy strengthens regularization relative to the retained-data average as
records disappear; changing that policy defines a different target.

\subsection{Adaptive weight decisions}
Suppress stage and output-row indices, and write $d$ for the stage's feature
width. Factor the rational matrix as
$H=L^\top\operatorname{diag}(\tau)L$, where $L$ is unit lower triangular and the
pivots $\tau_i$ are positive. This reverse LDL factorization determines the
coefficient $c_{ih}=L_{ih}$ carrying the rounding error from coordinate $h<i$
into coordinate $i$. Let $G_i$ be the finite set of allowed values for coordinate $i$, and let
$\operatorname{nearest}_{G_i}$ select the closest value. For a base-weight row $w$, let $v_i$ be the adjusted value and $q_i$ the selected code. Define
\begin{align}
 v_i&=w_i+\sum_{h<i}c_{ih}(w_h-q_h),\label{eq:recurrence}\\
 q_i&=\operatorname{nearest}_{G_i}(v_i).\label{eq:rounding}
\end{align}
This recurrence uses the established quadratic rounding viewpoint~\citep{quip}.
For a proposed real weight row
$y$, the distortion is $(w-y)H(w-y)^\top$. With $y_h=q_h$ for $h<i$, minimize
over the remaining real coordinates. The minimizing coordinate $i$ is $v_i$;
then round it to $G_i$. The suffix equations in Section~\ref{sec:coefficient}
give this identity. An exact midpoint selects the lower code, and endpoint
codes saturate. Collecting all stage outputs defines $\Qfix(R)$; this greedy
procedure makes one discrete choice at a time. The ridge term penalizes weight movement.

For experimental output row $r$ at stage $\ell$, the grid is
$s_{\ell,r}\{-8,\ldots,7\}$. Its scale is the smallest positive checkpoint-only dyadic
scale with at most 24 significant binary digits that covers the base weights
and gives finite exactly representable codes and midpoints. The scale is shared
across that row's coordinates. Archive precision and weight precision are
separate: the archive stores feature evidence, while these sixteen values define
the deployed four-bit weights.

Earlier decisions enter later values through~\eqref{eq:recurrence}. A certificate
must therefore establish the accepted prefix before using it to certify the next
code. The fixed teacher keeps later defining inputs independent of repaired weights.

\section{Certifying decisions from lossy evidence}\label{sec:certificate}
\label{sec:method}
Preparation evaluates each source through the frozen teacher and encodes a
canonical descriptor $D_{\ell j}$. Decoding returns entrywise bounds satisfying
\begin{equation}
 \underline X_{\ell j}\leq X_{\ell j}\leq\overline X_{\ell j}.
 \label{eq:containment}
\end{equation}
Preparation checks every actual feature value against its bounds. Metadata binds
the source and token identities, stage, target, codec, and a commitment to the
original feature words.

The implemented archive groups feature values into blocks and stores a shared
binary scale with a 48-bit index for each value. Decoding returns a closed
interval containing the original value. Values exactly on the archive grid can
be stored as exact points, and exceptional values use exact escapes. Thus the
verifier can combine uncertain and exact entries in one feature matrix. This
format and its outward arithmetic are specified in Appendix~\ref{app:codec}.

\subsection{From coefficient intervals to codes}
A request first validates its predecessor, deletion IDs, retained membership,
and target bindings. It keeps each surviving descriptor unchanged and processes
stages in order. A numerical solver proposes coefficients. A separate directed
verifier bounds their errors over every feature realization in the decoded box.
Using the accepted prefix in~\eqref{eq:recurrence}, it obtains an enclosure
$[\underline v_i,\overline v_i]$ for the next adjusted value.

For a grid $g_0<\cdots<g_{k-1}$, let $m_a=(g_a+g_{a+1})/2$. The decision cell
for an interior code $g_a$ is $(m_{a-1},m_a]$. Endpoint cells extend to infinity.
Acceptance requires the entire value enclosure to lie in one cell. The strict
lower boundary and inclusive upper boundary implement the lower-code tie rule.
A proposal close to a grid value is insufficient if its verified enclosure
crosses a cell boundary.

If a box cannot certify the stage within its admitted work, the service may
regenerate exact retained features and use a point certificate. It verifies that
replayed words and containment match preparation. Access accounting includes
every traversed ancestor stage. Temporary exact features do not replace the
compressed successor descriptors. Exhausting a CPU, memory, refinement, or replay
allowance ends the attempt without committing a complete replacement.

\paragraph{A proposal is a starting point.}
The numerical solver can use fast approximate linear algebra. Its output tells
the verifier where to look, but the verifier decides whether the proposed code
is determined by the archive. There are two sources of uncertainty: the stored
features span intervals, and the proposed linear solve has a residual. The
certificate accounts for both. Making the solver more accurate can reduce the
second source without changing the information available in the archive.

This separation follows verified numerical computing~\citep{rump} and adaptive
exact predicates~\citep{shewchuk}. Here the certified predicate is a rounding
choice that becomes an input to later choices. After accepting a prefix of
codes, the next check treats that prefix as fixed. A successful run therefore
builds a chain of exact discrete decisions from locally uncertain numerical
inputs. The bounds below make each link executable.

\subsection{An executable coefficient bound}
\label{sec:coefficient}
We give the link between a numerical solve and the adaptive coefficients.
For one realized feature matrix $X$, set $K=XX^\top$, $\beta=\lambda N_0>0$, and
$A=\beta I+K=N_0H$. Let $S_i=\{i,\ldots,d\}$ be the suffix beginning at
coordinate $i$, and abbreviate it by $S$. Subscripts select rows and columns:
$K_{h,S}$ is row $h$ restricted to $S$, and $A_{S,S}$ is the corresponding
square submatrix. Let $e_1$ be the first coordinate vector of that suffix. Then
\begin{equation}
 c_{ih}=K_{h,S_i}A_{S_i,S_i}^{-1}e_1,\qquad h<i.
 \label{eq:suffix}
\end{equation}
Let $\widehat z_i$ be a numerical proposal, held fixed throughout its check.
Suppose the verifier establishes
$\|e_1-A_{S,S}\widehat z_i\|_2\leq\eta_i$, where $\|\cdot\|_2$ is the Euclidean
norm. The coefficient error obeys
\begin{equation}
 \left|c_{ih}-K_{h,S}\widehat z_i\right|
 \leq\eta_i\min\left\{
 \frac{\|K_{h,S}\|_2}{\beta},
 \frac{\sqrt{K_{hh}}}{2\sqrt\beta}\right\}.
 \label{eq:radius}
\end{equation}
For uncertain features, directed arithmetic encloses the dot product
$K_{h,S}\widehat z_i$, the residual norm, the Gram-row norm, and its diagonal
uniformly over the feature box. Combining this dot-product enclosure with
\eqref{eq:radius} bounds the coefficient. The bound uses the positive semidefinite Gram of each realized feature matrix.
The resulting coefficient intervals feed the decision-cell check.
Appendix~\ref{app:bounds} gives both derivations.

\subsection{How much uncertainty is tolerable?}
\label{sec:margin}
The decision check gives a useful criterion for archive precision. Suppose the
coefficient intervals for the accepted prefix have centers $\bar c_{ih}$ and
radii $\delta_{ih}\geq0$. Define the adjusted center and propagated radius as
\begin{align}
 u_i&=w_i+\sum_{h<i}\bar c_{ih}(w_h-q_h),\label{eq:center}\\
 \rho_i&=\sum_{h<i}\delta_{ih}|w_h-q_h|.
 \label{eq:propagation}
\end{align}
For every admitted coefficient realization,
$|v_i-u_i|\leq\rho_i$ by the triangle inequality. If a proposed code has cell
$(a_i,b_i]$, the sufficient acceptance conditions are
\begin{equation}
 u_i-\rho_i>a_i,\qquad u_i+\rho_i\leq b_i.
 \label{eq:margin}
\end{equation}
At endpoint codes the corresponding infinite boundary imposes no restriction.
These expressions are exact arithmetic identities; an executable evaluation
must enclose the centers, products, sums, and comparisons outwardly as well.

\paragraph{When more information is necessary.}
The decision cell also identifies an information requirement. Suppose two
feature realizations admitted by the same descriptor produce different target
codes. A single code cannot be correct for both realizations. A verifier that
must cover the whole box must therefore request additional information before
accepting that decision. Retained-source replay supplies this information by
reducing the feature uncertainty to the original finite values.

The archive is consequently judged by the decisions it preserves. Losing a
feature bit can be harmless when every admitted realization produces the same
code. The relevant boundary is the edge of a rounding cell, and its distance
from the adjusted value depends on the already accepted prefix. This is why
certification follows the quantizer's decision order.

The archive-width bound in Appendix~\ref{app:width} connects cell width to
coefficient error. It explains why tighter archives and larger decision margins
help certification, while a smaller ridge or larger accumulated rounding errors
make the same archive harder to use.

\subsection{Choosing the numerical representation}
Let $X_h$ and $X_i$ be feature rows and $X_S$ contain the suffix rows.
The same coefficient has the token-space form
\begin{equation}
 c_{ih}=X_h(\beta I+X_S^\top X_S)^{-1}X_i^\top.
 \label{eq:dual}
\end{equation}
This follows by multiplying
$X_S^\top(\beta I+X_SX_S^\top)=(\beta I+X_S^\top X_S)X_S^\top$ by the respective
inverses. The identities allow a solver to work in either space. For
$B_i=\beta I+X_S^\top X_S$ and a fixed proposal $\widehat t_i$, a verified bound
$\|X_i^\top-B_i\widehat t_i\|_2\leq\xi_i$ gives
\[
 |c_{ih}-X_h\widehat t_i|\leq\|X_h\|_2\xi_i/\beta.
\]
Write $A\succeq B$ when $A-B$ is positive semidefinite. Since
$B_i\succeq\beta I$, its inverse has spectral norm at most $1/\beta$; this norm
is the largest singular value.
Outward enclosures make this bound uniform over a feature box. The token route
can propagate it through accumulated weighted features instead of materializing
every scalar coefficient.

For width $d$, retained tokens $T$, and output rows $r$, admission uses
structural work terms $dT^2$ for token-space coefficients and $d^2T+d^3$ for
feature-space coefficients, with $rd^2$ row work for the latter. The service uses these terms to admit its arrays and bounded schedule before feature access. Its original dispatcher prefers token space when
$4T\leq d$, and streamed feature space otherwise. The final matched study fixes
the token route for all point-valued solves. Actual runtime also depends on interval width, decoding, repeated
verification, and replay. Compatible controls receive the same kernels and
route choices.

\section{Correct models and reusable successor states}
\label{sec:correctness}
\begin{center}
\fbox{\parbox{0.92\columnwidth}{\small
\textbf{Repair procedure.} Prepare each source by evaluating its features,
encoding a descriptor, and checking containment. On deletion:\\
1. Validate the target, predecessor, IDs, and work allowance.\\
2. Keep surviving descriptors; propose and verify each stage's codes.\\
3. For an unresolved stage, replay retained sources if permitted, check their
words, and certify the point input. Abort if that stage remains uncertified.\\
4. Verify all stage extents, serialize state and trust records, and seal completion.
Publish a successor only after these checks.}}
\end{center}
A successful request has the following model guarantee.
\begin{theorem}[Exact code recovery]
\label{thm:codes}
Assume that features come from the frozen source-local evaluator and that trusted
descriptors satisfy~\eqref{eq:containment}. Each accepted certificate must be
valid for every feature realization in its supplied box, conditional on its
accepted prefix. Any fallback must reproduce the same finite features and
certify~\eqref{eq:recurrence}--\eqref{eq:rounding}. If the service commits every
required stage, the resulting model is $\Qfix(R)$.
\end{theorem}
Proof in Appendix~\ref{app:proofs}.

The state must also support the next request. Fix the codec, preparer,
representation rule, source ordering, provenance policy, and serialization.
Let $E(R)$ contain the retained canonical descriptors or exact pooled Grams
required by that representation. Let $\operatorname{encode}$ be its fixed
deterministic serialization. Define
\begin{equation}
 \begin{aligned}
 \mathcal S(R)=\operatorname{encode}\bigl(&\text{target},\Qfix(R),R,\\
                         &E(R),\text{provenance}\bigr).
 \end{aligned}
 \label{eq:state}
\end{equation}
Provenance here means retained-record identity and target/codec bindings.
Execution logs are external. \emph{Trust sidecars} are separate verification
records binding exact Gram payloads to source commitments. The canonical state
contains the fields in~\eqref{eq:state}; required sidecars are checked separately
and included in live bytes. Retrieval tokens or indexes and any source-access
obligations are also counted.

\begin{lemma}[Exact source subtraction]
\label{lem:subtract}
For fixed source-local features, $K(R)=\sum_{j\in R}X_jX_j^\top$.
Exact subtraction of trusted deleted-source contributions, with original
normalization unchanged, equals fresh retained-source accumulation.
\end{lemma}
Proof in Appendix~\ref{app:proofs}.

\begin{theorem}[Canonical successor equality]
\label{thm:state}
Under Theorem~\ref{thm:codes}, suppose descriptors are deterministic and retained
unchanged, Gram updates satisfy Lemma~\ref{lem:subtract}, and compared executions
use the same policies in~\eqref{eq:state}. A successful repair returns
$\mathcal S(R)$. Its bytes equal those of any successful certified fresh
reconstruction in that representation. The equality holds after every step of
a sequence of successful valid deletions.
\end{theorem}
Proof in Appendix~\ref{app:proofs}.

\paragraph{Why the guarantee composes.}
The argument has two layers. Within a weight row, the first verified choice is
correct for the true features because those features lie in the stored box.
If every earlier choice is correct, the next certificate uses the correct
prefix and proves the next choice. Across deletion requests, source locality
keeps each surviving record's descriptor unchanged. Fixed ordering and
serialization then make the next state a function of the retained collection.
This links the numerical guarantee to the object that the next repair reads.
The full induction and state-equality proofs are in Appendix~\ref{app:proofs}.

\begin{figure}[t]
\centering
\includegraphics[width=\textwidth]{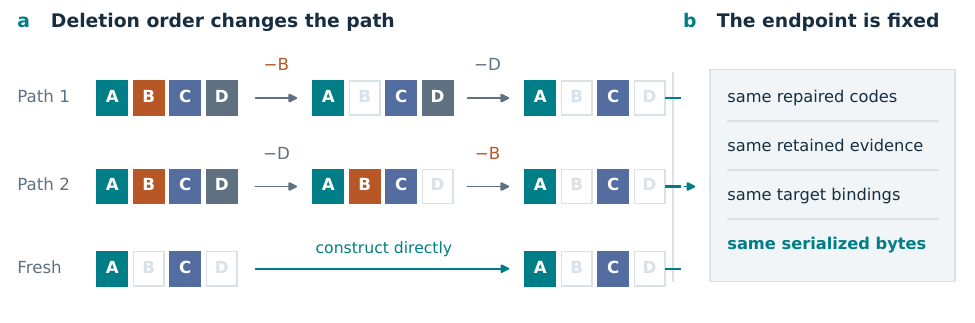}
\caption{Repeated repair preserves a reusable state. Each deletion arrow is a successful
certified repair. Different deletion orders reach the same canonical model and
state bytes when retained records and construction policies agree. Their
execution histories can differ.}
\label{fig:state}
\end{figure}

The reusable state lets a deployment continue from the repaired model rather
than retain an additional fresh-construction artifact. Figure~\ref{fig:state}
shows the consequence: two successful deletion paths ending at the same records
produce the same canonical state under the fixed policies.

\section{Evaluation design}
\label{sec:design}
We evaluate three questions separately: whether a complete repair is exact,
what resources it consumes, and how the fixed-teacher target affects predictions.
DistilGPT2 and GPT2 have approximately 82 and 124 million parameters (Hugging Face, \citeyear{distilgpt2}, \citeyear{gpt2card}), with 24 and 48 calibrated affine stages. The packed outputs contain 42,467,328 and 84,934,656 codes;
unchanged checkpoint components remain necessary for inference. Calibration
records are English C4 web text~\citep{c4}, each with 128 tokens.

\subsection{Comparators and complete accounting}
The \emph{cached lossless} arm stores exact feature values. The \emph{modern
lossless} arm selects the smallest complete descriptor among raw, zlib6,
byte-shuffled zlib6, Zstandard3, and byte-shuffled Zstandard3 encodings, with
fixed-order ties. Every candidate encoder is charged. \emph{Cold reconstruction}
extracts retained features from source records. The \emph{hybrid exact-Gram} arm
stores exact Grams at eighteen width-768 stages and lossless features at six
width-3072 stages in DistilGPT2. Our \emph{compressed} arm stores the 48-bit interval
descriptors. All arms target the same codes and are compared with a fresh
retained-input reconstruction in their respective state representation.
The earlier cold arm writes a lossless successor cache. We also measure a
minimal source-only state that stores codes, target bindings, and either retained
tokens or immutable references. It contains no feature cache or Gram matrix.
Stored tokens avoid external corpus access while still requiring feature
recomputation. Lossless caches need no feature replay, compression may replay
retained features, and hybrid subtraction may traverse deleted records.

A fresh constructor traverses retained tokens and compares complete model, state
and trust bytes. It shares the solver; independent arithmetic checks are separate.

Baseline request time includes predecessor reads, validation, attempted
certificates, accumulation, extraction, fallback, writes and cleanup. It excludes
caller context and controller overhead. Optimization and matched tables use
complete host time, including startup and admission. Compare times within each
table. Nested extraction is counted once.

For representation $a$, let $P_a$ be preparation cost and $C_{a,k}$ the complete
cost of its $k$th transition. After $m$ successive requests, the lifetime cost is
$L_a(m)=P_a+\sum_{k=1}^{m}C_{a,k}$. Preparation is charged once; every transition
starts from its own predecessor state.

Live storage includes codes, descriptors or Grams, targets, tokens or retrieval
indexes, provenance and trust sidecars. Checkpoint-inclusive totals count each
model once. Runtime/codec installations and audit archives are separate. Source
access counts record--stage feature traversals, including ancestors: replaying
one record through twenty-four stages counts twenty-four, regardless of disk reads.

With one shared extra codec installation of $I$ bytes, $n$ independently stored
states save space when $\sum_{j=1}^n(B_{L,j}-B_{C,j})>I$, where $B_L,B_C$ are
complete state sizes. Charging the full 23.871\,MB installation in the
thirteen-record study leaves 10.089\,MB saved at twelve records but 6.873\,MB
extra at six. Two separate six-record states sharing it would save 10.124\,MB.

\subsection{Studies and their selection history}
\label{sec:studies}
The first study compares all five arms on thirteen previously unexposed
training records. It deletes the first ID-sorted record, then the next six:
$13\to12\to6$, with normalization 1664 and ridge $1/100$. The second holds
that root and target fixed and evaluates reference and optimized versions of the
compressed and modern lossless arms. Both optimized arms receive the compatible
token-neighbor kernel. Compression adds a native decoder; modern lossless adds
bounded reuse of decoded descriptors. Each package is evaluated as a whole.

The third study matches both checkpoints on four exposed records, deletion
$4\to3\to2$, normalization 512, and ridge $1/100$. Every point-valued solve uses the existing
token-space coefficient route, fixed before execution for all four cells and both fresh oracles.
Box and Gram policies remain unchanged. Each request runs in a fresh process on
the same host with one CPU and 16\,GiB memory. The grid-storage guard permits
1,327,104 scalar entries. Sealed preparation artifacts are reused and their costs retained.
These historical timing cells are single observations with uncontrolled OS cache;
the optimization screen reverses endpoint order.

Additional studies check predictive quality, reconstruction from retained
tokens, two disjoint calibration roots, six balanced timing blocks, and fresh
dependency installation. Each serves a separate question. Selection history and
all failed attempts are preserved in Appendix~\ref{app:history}.

\section{Complete repair results}
\label{sec:results}
\subsection{Earlier service and optimization studies}
All ten model/state comparisons pass on the $13\to12\to6$ trajectory.
Compression uses 333.497/178.333\,MB at twelve/six records, versus
367.456/195.330\,MB for modern lossless, without replay. It is slower at both
endpoints. Hybrid storage is smaller and faster at twelve records, but larger
and slower at six; it traverses 24/144 deleted source--stage pairs.
All eight optimization-screen comparisons also pass without replay. Complete
optimized compressed/lossless times are 3,931.646/3,967.523 seconds at twelve
records and 848.119/752.336 at six. Including preparation gives a 6.89\% compressed
penalty. Each cell is one observation.

\subsection{Matched repair across two checkpoint depths}
All sixteen matched model/state/trust comparisons pass, covering both successors
and every stage. Optimization improves both representations, but optimized
compression takes longer at all four settings (Table~\ref{tab:matched}).

\begin{table*}[t]
\centering\small
\begin{tabular}{@{}llrrrrrr@{}}
\toprule
 & & \multicolumn{3}{c}{Complete host time (s)} & \multicolumn{3}{c}{Live state (MB)} \\
Checkpoint & Records & Compressed & Lossless & C/L & Compressed & Lossless & Tokens-only \\
\midrule
DistilGPT2 & 3 & 411.279 & 286.419 & 1.4359 & 100.751 & 109.248 & 23.171 \\
 & 2 & 325.131 & 179.706 & 1.8092 & 74.891 & 80.536 & 23.170 \\
GPT2 & 3 & 1,544.049 & 580.147 & 2.6615 & 201.504 & 218.689 & 46.344 \\
 & 2 & 615.039 & 326.341 & 1.8847 & 149.784 & 161.210 & 46.343 \\
\bottomrule
\end{tabular}
\caption{Matched $4\to3\to2$ targets. Time compares optimized compression and
modern lossless; C/L is their ratio. Each timing cell is one observation.
Tokens-only storage is from the separately audited minimal source-only study.
All live sizes include embedded model codes, target metadata and trust sidecars;
the unquantized checkpoint and shared runtime are excluded.}
\label{tab:matched}
\label{tab:storage}
\end{table*}

At three GPT2 records, both compressed cells replay
144 source--stage record pairs after refusal at the final-block MLP
up-projection. Optimized compressed stage work takes 1,458.767 seconds, including
695.104 seconds of source extraction, versus 476.578 seconds for modern lossless.
Six of eight compressed requests use no source replay; all eight lossless requests use none.
A posthoc comparison of the saved optimized-compressed codes finds 4,150,626
and 3,746,142 predecessor-to-successor changes for DistilGPT2, and 8,993,197
and 8,080,117 for GPT2. Each transition changes 8.82--10.59\% of codes.
All changes occur in stages certified without replay except 245,692 in the
first GPT2 endpoint's replayed stage.

At two DistilGPT2 records, compression remains slower without replay: stage
work takes 267.560 seconds versus 114.651 for modern lossless. Thus cheaper
validation does not remove the certification cost.

\subsection{Two additional roots and deletion order}
Two disjoint four-record roots use the nine historical records outside the
matched root. A frozen SHA-256 ranking assigns four records each before new
quantization. Ascending and descending ID deletion give $4\to3\to2\to1$ paths,
with normalization 512 and ridge $1/100$. This adds correctness coverage on
exposed records, without new quality evaluation.

All twelve compressed successors match separate fresh constructors in model,
state and trust bytes; each transition changes 6.98--9.81\% of codes. Eleven
requests avoid replay. Root one's ascending two-record endpoint refuses one
attention-projection row, then replays 48 source--stage pairs successfully. The stage had certified
2,303 rows before the unresolved choice triggered replay. Replay thus varies
with membership and path at fixed precision. Live states
are about 100.751, 74.891 and 49.030\,MB at three, two and one records.

\subsection{Minimal storage and retained-token replay}
Eight source-only requests cover both checkpoints, endpoints and token-storage
modes. All model/state/trust artifacts equal fresh counterparts; codes equal the
cached methods. Table~\ref{tab:matched} counts codes once and includes all state
metadata. Neither mode retains features.

Feature reconstruction traverses 72/48 source--stage pairs for DistilGPT2 at
three/two retained records, and 144/96 for GPT2.

Keeping references instead of tokens saves only 1,737 bytes at three records and
1,129 bytes at two. Guaranteed replay then additionally needs 3,527 or 2,323 bytes
of retained-token provider records. A provider shared across states is charged once.
Availability checks before neural computation cross retained/deleted provider
access. Tokens resolve in all four regimes; references refuse whenever retained
access is absent. No deleted ID is looked up. External corpus access and feature
recomputation are therefore separate costs.

\subsection{Repeated three-arm timing}
We fix the quality-qualified original DistilGPT2 $4\to3$ target and compare
compression, modern lossless and stored-token reconstruction. Six blocks cover
all six arm-order permutations, shuffled with seed 14820261102. Each arm starts
a fresh process on one CPU; arms within a block run sequentially and six blocks
run concurrently on the shared host, with natural OS caches. Recorded affinity
is one core per worker. The clock includes context, predecessor validation,
reconstruction, atomic publication and cleanup; subsequent historical-output
comparison is outside it.

\begin{figure}[t]
\centering
\includegraphics[width=\textwidth]{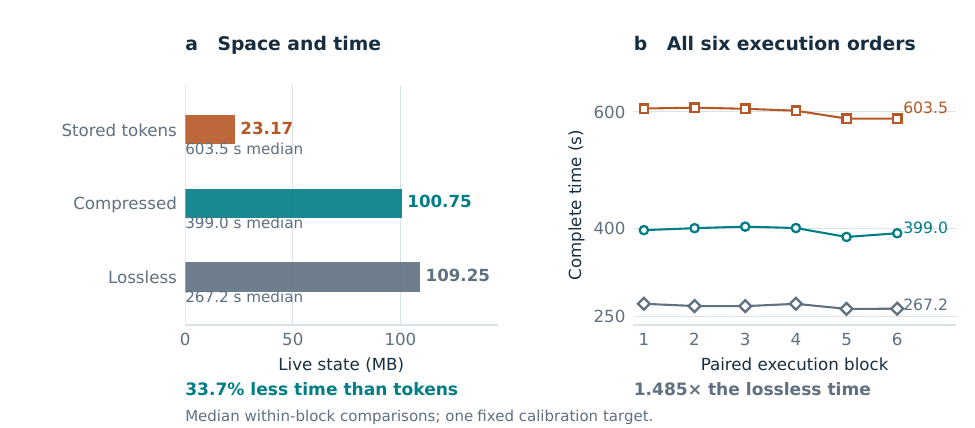}
\caption{Three archive choices for one quality-qualified DistilGPT2 repair from
four records to three. (a) Complete live bytes and median request times. (b) The eighteen observed
requests, grouped by paired block; right-hand labels give arm medians. Six blocks cover all execution orders on one calibration root.
Live state includes codes and trust records; shared checkpoint and installation
bytes are separate.}
\label{fig:tradeoff}
\end{figure}

All eighteen model/state/trust triples match the audited fresh-constructor
outputs. Figure~\ref{fig:tradeoff} shows storage and latency. Median paired
compressed/lossless ratios are 1.485 (range 1.465--1.510), and compressed/token
ratios are 0.663 (0.655--0.667). Compression and lossless perform no replay;
each token request traverses 72 source--stage pairs.

For an illustrative budget selected after these runs, a 105\,MB live-state limit
and 500-second request limit admit only compression among the three arms. Shared installation/checkpoint bytes are extra.

\subsection{Predictive cost of the fixed teacher}
\label{sec:quality}
We evaluate the exact saved targets used in the matched repair study. A new,
outcome-blind selection gives 320 articles from 2,633 eligible records in a
bounded frame of 3,563 complete C4 validation records. The entire frame is
reserved against reuse. Prior inspected frames and calibration records are
excluded. Each article supplies 127 predictions from its first 128 tokens.
The tokenizer and article IDs match across checkpoints.

The matched sequential constructor uses the same retained records, normalization
512, ridge and weight grids. Its later features use all preceding quantized
outputs. This isolates the fixed teacher within our calibration family.
The practical control uses published GPTQ code at commit
\texttt{2d65066e}, with four-bit symmetric per-row grids, block size 128,
damping 0.01, no grouping, activation ordering or MSE tuning. We guard only its
CUDA synchronization and cache-clear calls for CPU execution. Its float32 weights,
features, fitted grids and Hessian differ from our target.

Let $\ell_{f,j}$ and $\ell_{s,j}$ be the mean negative log loss on article $j$
for the fixed and sequential constructors, respectively. Loss averages the
surprise assigned to the observed next tokens. Exponentiating the mean loss
gives perplexity. The pooled fixed-to-sequential perplexity ratio is $\exp(\frac1{320}\sum_j(\ell_{f,j}-\ell_{s,j}))$.
A PCG64 bootstrap with seed 124 uses 20,000 shared whole-article draws.
Four primary fixed/sequential contrasts use one-sided 98.75th-percentile bounds,
with nominal familywise level 95\%. The frozen guard requires each pooled ratio
and upper bound to be at most 1.05, and each observed article ratio at most 1.20.

\begin{figure}[t]
\centering
\includegraphics[width=\textwidth]{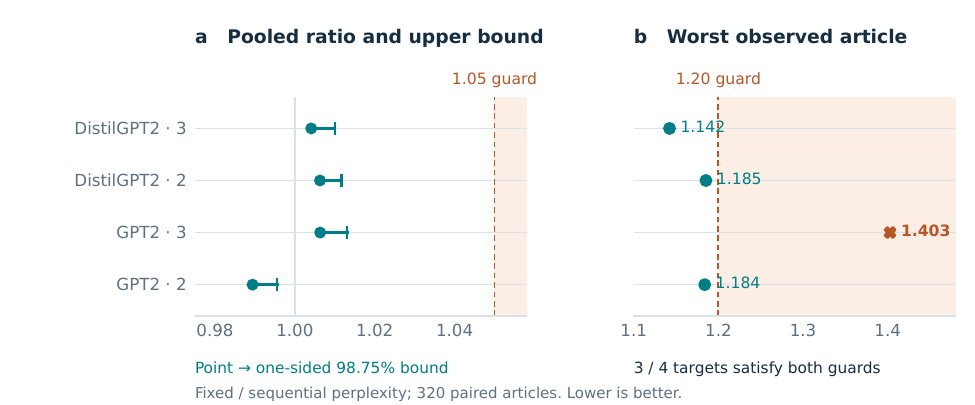}
\caption{Predictive quality of the four repaired targets on the same 320 articles.
Ratios compare fixed-teacher calibration with the matched sequential constructor.
Dots and capped segments show pooled ratios and one-sided upper bounds.
Dashed lines mark the guards; the orange cross identifies the failed article guard. Exact values and the practical GPTQ comparator appear in
Table~\ref{tab:quality}.}
\label{fig:quality}
\end{figure}

Three of four primary guards pass (Figure~\ref{fig:quality}). GPT2 at three
records fails only the observed-article guard: one of 320 ratios is 1.402707,
above the 1.20 limit. All pooled guards pass.
The fixed targets have 11.8--15.4\% higher perplexity than the original checkpoints.
Their perplexity is 7.7--11.5\% lower than the practical GPTQ controls.
Neither method is tuned on these evaluation articles.

The audit covers 4,480 article losses, with parameter-word and NumPy/Torch checks before evaluation.

\section{Relation to prior work}
\label{sec:related}
GPTQ~\citep{gptq} fits grids and propagates quantized block outputs; our teacher
and grids define a different target. QuIP~\citep{quip}
analyzes LDL-based adaptive rounding. \citet{babai} connect reverse-order GPTQ
to Babai's nearest-plane algorithm, with a no-clipping distortion bound.
These methods assume known calibration geometry. We certify adaptive decisions
when only feature enclosures remain. QSS~\citep{qss} instead uses a frozen schema
and additive prediction corrections; deleting schema-training data requires
rebuilding its affected instance.

\citet{ginart} combine quantized $k$-means with stability tests and retraining.
Exact-Fun~\citep{exactfun} corrects gradients and resumes quantized federated
training. MEDU~\citep{medu} compresses distributed-training updates and bounds
retraining deviation. These address different learning tasks, whereas our output
contract is exact retained-set weight codes and reusable repair state.

QEBVerif~\citep{qebverif} bounds quantization-induced inference differences with
reachability analysis and MILP. ExecCert~\citep{execcert} uses executable residual
certificates and margins for discrete prediction agreement. Our certificate
covers an adaptive chain of weight decisions over uncertain features.

\section{Using the archive in a maintenance service}
\label{sec:deployment}
The archive choice depends on which resource is scarce. A deployment that can
rerun calibration cheaply can keep token records and avoid feature storage.
A deployment with frequent repairs and ample storage can keep lossless features.
The compressed representation is useful when feature recomputation is expensive
and the lossless state exceeds the available archive budget. Figure~\ref{fig:tradeoff}
measures these three choices for the same successful repair.

Work limits also constrain the archive choice. The current plan reserves enough
work to replay retained features if verification needs them. For the tested
DistilGPT2 shapes, it admits four records and rejects 13, 32, and 128 records
(Appendix~\ref{app:codec}). Admission uses the stage and request budgets before feature extraction.
The earlier thirteen-record study used a different policy.
Once a repair commits, the next request can use its retained evidence and model codes.

Certification also gives an operational interpretation to archive precision.
Smaller feature cells reduce uncertainty, but the useful quantity is whether
that uncertainty can change a weight decision. A large margin can tolerate a
wide cell; a near-boundary decision can require replay even after many other
rows have been certified. Recording replay at the request level therefore
connects the numerical mechanism to the observed latency.

\section{Conclusion}
An archive can lose exact calibration features while preserving enough evidence
to recover exact weight choices. Source-local features, verified decision cells
and canonical successor states make this possible across repeated deletions.
The resulting service adds a measured storage--latency option between retaining
tokens and retaining lossless features. Exact model maintenance can therefore
be designed around the decisions that must survive, rather than the feature
bits that were originally computed.
\label{page:main-end}

\clearpage
\appendix
\section{Proofs of exact model and state recovery}
\label{app:proofs}
\subsection{Theorem~\ref{thm:codes}: exact code recovery}
\begin{proof}
Source locality makes each surviving feature matrix equal to its retained-only
reconstruction. It lies inside the prepared box. A valid first-coordinate
certificate therefore selects the target code. Suppose the earlier accepted
codes equal the target prefix. The next certificate's premise is then satisfied,
so its selected code also equals the target. Induction establishes each row.
A successful fallback uses the same features and target, giving the same
conclusion. The fixed teacher makes this argument apply to every stage without
changing later defining inputs. The complete extent check covers the entire
committed model.
\end{proof}
\subsection{Lemma~\ref{lem:subtract}: exact source subtraction}
\begin{proof}
Each source contribution is unchanged by other records' deletion. Finite sums
over disjoint source sets are additive in rational arithmetic. Subtracting the
removed summands leaves the retained sum. Canonical integer scaling and
serialization remove dependence on the order of additions and deletions.
\end{proof}
\subsection{Theorem~\ref{thm:state}: canonical successor equality}
\begin{proof}
The model agrees by Theorem~\ref{thm:codes}. Retained descriptors agree because
their source-local inputs and encoder agree. Pooled Grams agree by exact
subtraction and canonicalization. Membership, target, provenance, and encoding
policies are identical, so each serialized component agrees. Apply the same
argument at each successor.
\end{proof}

\section{Coefficient bounds and archive precision}
\label{app:bounds}
\subsection{The suffix identity}
In this appendix, $\|\cdot\|_2$ on matrices denotes the spectral norm, and
$A\succeq B$ means that $A-B$ is positive semidefinite. The diagonal matrix
$D$ below contains the positive pivots in the reverse factorization.
To prove the identity, factor $A=L^\top D L$. Scaling $H$ changes the diagonal
factor, not $L$. With $S=S_i$, the suffix and cross blocks are
\begin{align*}
 A_{S,S}&=L_{S,S}^\top D_{S,S}L_{S,S},\\
 A_{h,S}&=L_{S,h}^\top D_{S,S}L_{S,S}.
\end{align*}
Their product with $A_{S,S}^{-1}e_1$ is
$L_{S,h}^\top L_{S,S}^{-\top}e_1=L_{ih}$: the first column of the unit upper
triangular inverse is $e_1$. Since $h<i$, $A_{h,S}=K_{h,S}$, proving~\eqref{eq:suffix}.

\subsection{Residual-to-coefficient error}
For the first bound, write the error as
$K_{h,S}A_{S,S}^{-1}(e_1-A_{S,S}\widehat z_i)$ and use
$A_{S,S}\succeq\beta I$. For the second, use $K_{h,S}=X_hX_S^\top$.
Each singular value $s$ of $X_S$ contributes $s/(\beta+s^2)$ to the norm of
$X_S^\top(\beta I+X_SX_S^\top)^{-1}$. This is at most $1/(2\sqrt\beta)$, while
$\|X_h\|_2=\sqrt{K_{hh}}$. Multiplication by the residual bound proves the claim.

\subsection{Archive-width condition}
\label{app:width}
\paragraph{From archive width to coefficient error.}
Let $\bar X$ be the box center and $E$ its entrywise radius. Set
$\epsilon=\|E\|_F$ and $\kappa=\|\bar X\|_F$, where $\|\cdot\|_F$ is the
square root of the sum of squared entries. Let $\bar K=\bar X\bar X^\top$ and $\bar A=\beta I+\bar K$. Define
\[
 \gamma=2\kappa\epsilon+\epsilon^2,\qquad
 D_{ih}=\frac{\gamma}{\beta}
       +\frac{\|\bar K_{h,S_i}\|_2\gamma}{\beta^2}.
\]
Let $c^0_{ih}$ be the exact coefficient at $\bar X$. Every feature matrix in
the box satisfies $|c_{ih}-c^0_{ih}|\leq D_{ih}$. To see this, write
$X=\bar X+\Delta$ with $\|\Delta\|_2\leq\epsilon$, giving
$\|K-\bar K\|_2\leq\gamma$. Both regularized suffix inverses have norm at most
$1/\beta$. The resolvent identity bounds their difference by $\gamma/\beta^2$;
expanding $K_{h,S}A_{S,S}^{-1}-\bar K_{h,S}\bar A_{S,S}^{-1}$ proves the bound.

Use $c^0_{ih}$ for $\bar c_{ih}$ in~\eqref{eq:center}. Along its accepted
prefix, use $D_{ih}$ for $\delta_{ih}$ in~\eqref{eq:propagation}.
Equation~\eqref{eq:margin} then gives a sufficient archive-width condition. For block cell widths $\Delta_b$, $\epsilon^2$ is the sum of
$(\Delta_b/2)^2$ over non-exact entries; exact escapes contribute zero.
Smaller cells reduce this bound, but small ridge and large earlier residuals
amplify it. This conservative analytical bound is not a prediction of the
bounded implementation's success. If two realizations give different codes,
no uniform certificate exists. Even when all agree, interval dependence can
cause refusal. An exact midpoint has zero two-sided margin; refinement alone
need not resolve it.

\section{Archive format and operational boundary}
\label{app:codec}
The codec groups 256 token-major values into blocks. For a block $b$, let $p=48$ be the index
precision and $e_b=\max_{x\in b}\lfloor\log_2|x|\rfloor$, assigning zero exponent
$-1074$. Block $b$ uses step $\Delta_b=2^{\max(e_b-p+2,-1074)}$ and signed
$p$-bit indices $\lfloor x/\Delta_b\rfloor$. Two-bit tags distinguish closed
cells, exact grid values, and exact binary64 escapes near overflow. Endpoints are
exactly representable dyadics. Escapes and metadata count toward storage, so
48-bit indices do not imply a uniform 25\% archive saving. The structural work terms in
Section~\ref{sec:certificate} are admission proxies, not bounds on the complete
verification cost. The code-change analysis classifies stages, not the individual
codes that needed replay. The quality maximum concerns the sampled articles;
its bootstrap concerns the bounded sampling frame.

The admission check in Section~\ref{sec:deployment} uses caps of
$64\times10^9$ work units per stage and $10^{12}$ per request. At thirteen records,
the widest point solve alone requires $234.68\times10^9$ units. The canonical complete service supports
48-bit archives. Lower-bit codec encodings alone do not establish a service
precision--success curve.

Equality is representation-specific and excludes execution histories.
The trusted base includes the finite evaluator, outward arithmetic, runtime and
immutable input provenance. Hash commitments detect changed bytes, not semantic
containment or a hostile host. Positive ridge ensures invertibility, not completion.

The task removes records from calibration membership. It does not remove
information learned during checkpoint pretraining. The target fixes its teacher,
normalization, grids and finite evaluator. Changing any of these defines a
different reconstruction task. The clipped greedy quantizer need not globally
minimize discrete distortion. The two evaluated checkpoints belong to the GPT
family; their code counts quantify coverage rather than architectural diversity.

The 105 MB / 500 second example in the main text is an operating window chosen
after observing the six timing blocks. It is not a latency guarantee. The timing
blocks are process repetitions on one root, not independent calibration samples.
Natural operating-system caches and shared-host activity are part of the measured
conditions. Three of the four matched predictive-quality guards pass; the GPT2
three-record case fails the article-wise criterion. No predictive-quality
measurement was added for the two additional roots.

\section{Detailed predictive-quality results}
\label{app:quality}
The following table reports the exact saved-target results visualized in
Figure~\ref{fig:quality}. Fixed is the declared fixed-teacher constructor;
Sequential is its matched control; GPTQ uses the practical settings stated in
Section~\ref{sec:quality}. The pooled ratio and upper bound summarize paired
article losses. Maximum is the largest observed article ratio.

\begin{table*}[t]
\centering\small
\begin{tabular}{@{}lrrrrrrr@{}}
\toprule
 & & \multicolumn{3}{c}{Perplexity} & \multicolumn{3}{c}{Fixed/sequential ratio} \\
Checkpoint & Records & Fixed & Sequential & GPTQ & Pooled & Upper & Maximum \\
\midrule
DistilGPT2 & 3 & 55.0773 & 54.8526 & 60.6383 & 1.004098 & 1.009974 & 1.142267 \\
DistilGPT2 & 2 & 55.2139 & 54.8684 & 59.7992 & 1.006297 & 1.011671 & 1.185240 \\
GPT2 & 3 & 48.0415 & 47.7394 & 53.0447 & 1.006327 & 1.013043 & 1.402707 \\
GPT2 & 2 & 47.2964 & 47.8027 & 53.4193 & 0.989409 & 0.995582 & 1.183777 \\
\bottomrule
\end{tabular}
\caption{Matched-target quality on the same 320 articles. Upper is the one-sided
98.75\% paired bootstrap bound. Original-checkpoint perplexities are 49.2671
(DistilGPT2) and 41.6241 (GPT2). GPTQ is a practical reference under the frozen
settings above, with a different numerical target.}
\label{tab:quality}
\end{table*}

\section{Selection history and preserved failures}
\label{app:history}
Two quality studies evaluate the earlier 1664-normalized DistilGPT2 target and
the four matched targets on separate article frames. Target selection preceded
these tests: a nearest-rounded teacher failed a pooled guard with a 5.92\%
perplexity increase; the original-checkpoint teacher was selected using eight
exposed articles. A 40-bit archive refused certification before the separately
registered 48-bit study. Initial matched GPT2 certification also refused; a
separate stage diagnostic motivated the prospective point-token policy. These
are tests of the resulting fixed configurations.

The repeated-timing predecessor encountered a tuple-interface error in six token
arms. Six cached arms succeeded and six dependent arms were cancelled. None of
these outcomes enters the corrected eighteen-cell timing study. The corrected
study was separately registered with its own immutable sources. Earlier output
reporting and dependency-installation failures also retain their original labels
and CPU charges. Auditing a saved output does not change a producer's failure
status. No consumed registered attempt is retried.

\section{Runtime, data and reproducibility details}\label{app:runtime}

\paragraph{Implementation and data.}
The CPU runtime uses CPython 3.12.14, NumPy 2.3.5, OpenBLAS 0.3.30,
gmpy2 2.3.2, tokenizers 0.23.2, GCC 12.2, and Zstandard 1.5.7 through python-zstandard 0.25.0
on x86-64 Linux. Binary64 defines the reference target; lower-precision targets
need separate correctness and quality evaluation. The earlier quality study uses an NVIDIA A100 80GB. The new matched study
uses one CPU, Python 3.10.19, NumPy 2.2.6 and Torch 2.10.0. Calibration retains
the pinned finite CPU runtime; likelihood libraries do not define its target.
Citations pin model revisions. C4 revision \texttt{1588ec454efa}. The thirteen-record root comes from
complete records in the first 2\,MiB compressed prefix of English training
shard 2. Quality uses validation shard 1 for the earlier study and shard 2 for the
matched study, each with separate 8\,MiB transfer and decoded-frame bounds.
Records use the first 128 tokens without beginning/end markers, with positions
reset per source. Selection excludes exact IDs, text/normalized-text/URL hashes,
and token prefixes of lengths 16, 32, 64, and 128. Sampling is within these bounded
frames, not uniform across C4. Earlier development included WikiText-2~\citep{wikitext}.

\paragraph{Independent arithmetic and transaction checks.}
Independent rational checks validate the suffix identities and decision cells.
For the archive-width bound, 486 boxes with $2\times2$ centers in $\{-1,0,1\}$,
radii $1/16,1/64$, and ridge $1/4,1,4$ pass 39,366 endpoint/interior comparisons.

The actual Linux production kernels pass 406 generated cases against independent
rational Gauss--Jordan solves and conditional minimization. Of 202 native
sum/product cases spanning binary exponents $-1074$ to $1000$, 179 enclose all
exact corners and 23 overflow cases refuse. Thirty-six point and twelve box
coefficient cases cover $d=2$--4, $T=1$--3, underflow and 228 box realizations.
Both token and streamed dispatch accept and match 92 of 96 point cases, refusing
four. All 48 box cases accept with 912 exact comparisons; ten tie, near-tie,
clipping, subnormal and cancellation cases match, and two full-overflow cases
refuse. The references do not use the production reverse-factor implementation.
Native tiny-service aborts after proposal, during replay, before seal and before
publication all preserve the predecessor without exposing a completed successor.

\paragraph{Fresh-environment reproduction.}
A fresh directory rebuilds NumPy, GMP and Zstandard from three public wheels.
Using only the declared original checkpoint and token records, a DistilGPT2
$4\to2$ preparation/deletion/fresh-constructor/audit chain matches all model,
state and trust bytes. Dependency/input hashes and 406 native cases pass. The
original Python image and hardware remain fixed; C4 is not retokenized.

\paragraph{Executable arithmetic.}
Interval products enclose all endpoint products; sums accumulate outward at each
step using adjacent binary64 numbers. Exact zero shortcuts are checked explicitly.
Squared norm bounds accumulate upper magnitudes. Write $\operatorname{fl}$ for
binary64 rounding to nearest and $\operatorname{nextdown}$ for the next lower
representable number. For squared radius $s>0$,
choose even $e$ so $a=s2^{-e}\in[1/2,2)$. Accept a finite nonnegative proposal
$r$ only if $\operatorname{nextdown}(\operatorname{fl}(r^2))\geq a$; return
$r2^{e/2}$. Starting
from $\operatorname{sqrt}(a)$, test at most eight successive upward-adjacent
proposals; $s=0$ returns zero. Overflow, nonfinite
bounds, and failed runtime checks cause refusal. Gradual underflow is required.
The native compiler disables fast math and fused contraction. Approximate
inverses and BLAS solves propose values; directed checks authorize codes.
The service caps point refinement at sixteen coordinates and disables rational
fallback: its maximum exact rank and exact-coordinate count are both zero. A midpoint uses the lower code
only when its exact value or full enclosure establishes that decision cell.

Feature evaluation uses coordinate-order binary64 products and sums, without
BLAS reduction or fused multiply-add. Directed MPFR bounds must round to one
binary64 word. An ordered 104-bit batch path precedes scalar refinement from 96
to at most 3072 bits, then refusal. Execution binds evaluator sources, Python,
math libraries, CPU dispatch and backend manifests. Proposal libraries use one
thread. Changed bindings require requalification; replay must match the original
feature words.

Numerical CPU seconds are 47,767 (service), 35,258 (optimization), 20,526
(matched, including failures/diagnostics), 7,526 (earlier quality), and 9,084.405
(matched quality). The later source-only, arithmetic/output-check, clean-reproduction, root-extension
and timing campaigns use 37,621.897 additional allocation CPU seconds, including
failures. The unresolved 12,602-second historical reservation remains separate;
these records are not complete all-history accounting.

\paragraph{Data use and broader impact.}
Auditable calibration membership can help maintain models built from an approved
collection. Presenting this repair as complete model unlearning could mislead
users about privacy. A deployment should state which calibration records it
removes and that information learned during pretraining remains outside the
repair contract.

Model cards declare Apache 2.0 for DistilGPT2 and MIT for GPT2; C4's
ODC-BY and Common Crawl conditions do not establish rights to every page.
Logical calibration deletion leaves external corpora and audit archives intact.
No content-level privacy or demographic audit was performed.

\paragraph{Code and results for review.}
The accompanying supplement provides the stage verifier, independent rational
tests, and instructions for reconstructing the two-weight example in
Section~\ref{sec:intuition}. It includes all eighteen timings behind
Figure~\ref{fig:tradeoff} and a script that recomputes the paired comparisons.
Full-model reconstruction requires the pinned inputs and runtime described above.

\end{document}